\documentclass[11pt]{article}

\usepackage[preprint]{acl}

\usepackage{times}
\usepackage{latexsym}

\usepackage[T1]{fontenc}
\usepackage[utf8]{inputenc}

\usepackage{microtype}

\usepackage{inconsolata}

\usepackage{graphicx}
\usepackage{amsmath}
\usepackage{booktabs}
\usepackage{multirow}
\usepackage{enumitem}
\usepackage{amsfonts}
\usepackage{placeins}

\usepackage{xcolor}
\usepackage{hyperref}

\title{CATS: Evaluating Agentic LLMs Without Rollouts via Capability-Aware Trajectory Scoring}
\author{
 \textbf{Wenkai Chen\textsuperscript{1}},
 \textbf{Tianshu Li\textsuperscript{2}},
 \textbf{Wenyong Huang\textsuperscript{2}},
 \textbf{Yichun Yin\textsuperscript{2}},
\\
 \textbf{Lifeng Shang\textsuperscript{2}},
 \textbf{Chengwei Qin\textsuperscript{1}}
\\
\\
 \textsuperscript{1}Hong Kong University of Science and Technology (Guangzhou)\\
 \textsuperscript{2}Huawei Technologies Co., Ltd.
\\
 \small{
   \textbf{Correspondence:} \href{mailto:email@domain}{chengweiqin@hkust-gz.edu.cn}
 }
}

\begin{document}
\maketitle
\begin{abstract}
Standard LLM agent evaluation relies on costly live rollouts that primarily capture coarse-grained agentic capabilities and are impractical for unadapted base models.
Recent work replaces rollouts with static trajectory scoring via next-token prediction, yet still struggles with fine-grained capability diagnosis and evaluation efficiency.
To bridge this gap, we introduce Capability-Aware Trajectory Scoring (CATS), a zero-rollout framework for efficient, fine-grained capability diagnosis across both instruction-tuned and base models.
CATS localizes distinct capability spans offline in verified teacher trajectories, projects them onto each candidate model's tokens, and aggregates their next-token rank signals to quantify each capability.
To bound prefill cost and improve efficiency, CATS employs span-anchored \emph{First-$k$} selection to evaluate the union of each capability's earliest $k$ evidence turns, scoring roughly one-tenth of turns while preserving diagnostic fidelity.
On multi-turn agent tasks, CATS recovers the exact rollout ranking of seven cross-family instruction-tuned models and aligns closely across ten capabilities (macro Spearman $\rho = 0.975$), cutting total evaluation compute by over $30\times$.
Across pre-training base checkpoints, it tracks capability-specific emergence and predicts downstream agentic potential, supporting practical pre-rollout screening.

\end{abstract}

\section{Introduction}
\label{sec:intro}
As agentic capabilities become increasingly central to large language models (LLMs)~\cite{yehudai2026survey,jiang2025adaptation}, efficient and reliable agent evaluation is essential throughout model training.
However, current practice largely relies on live rollouts over interactive multi-turn benchmarks~\cite{jimenez2024swe,xie2024osworld,merrill2026terminal}, which incur prohibitive cost and latency because each candidate must perform sequential autoregressive inference interleaved with sandboxed environment feedback.
Moreover, end-to-end rollout outcomes primarily capture coarse-grained task success, offering limited diagnostic visibility into a model's performance across fine-grained agentic capabilities.
Even more critically, unadapted base checkpoints lack reliable instruction-following and tool-calling abilities, making standard interactive agent benchmarks impractical before post-training and hindering early tracking of capability emergence.

Static trajectory scoring~\cite{yu2026before} offers a promising zero-rollout alternative by evaluating candidate models via next-token prediction over fixed, verified teacher trajectories.
Conditioning on a fixed interaction history eliminates compounding multi-turn errors, converts sequential inference into batchable forward passes, and enables evaluating unadapted base checkpoints without requiring valid tool-call generation.
Yet extending static scoring to general-purpose multi-turn trajectories remains limited in fine-grained capability diagnosis and evaluation efficiency.
Because these trajectories consist largely of generic conversational text and formatting, scoring all tokens uniformly dilutes sparse capability-critical signals and collapses distinct capabilities into a single overall score.
Even on capability-relevant tokens, standard likelihood-based metrics remain sensitive to cross-family differences in vocabulary, calibration, and prompt formatting~\cite{phan2026cross,hua2025flaw}.
Meanwhile, scoring every turn across long horizons incurs substantial prefill overhead as prefix contexts grow with trajectory length, whereas reducing this overhead via capability-blind turn pruning risks omitting unevenly distributed or late-emerging agentic capabilities.

To address these challenges, we introduce \textbf{C}apability-\textbf{A}ware \textbf{T}rajectory \textbf{S}coring \textbf{(CATS)}, a zero-rollout framework for efficient, fine-grained capability diagnosis across both instruction-tuned and base models.
CATS separates capability-critical signals from generic filler by localizing distinct capabilities into offline, tokenizer-free character spans within verified teacher turns, anchoring identical semantic evidence across diverse model families.
At evaluation time, CATS serializes trajectories using native templates for instruction-tuned models and the frozen templates of their instruction-tuned counterparts for base checkpoints, projecting these shared spans onto each candidate's content tokens.
It then aggregates next-token rank signals via the Top-5 hit rate, which is invariant to strictly monotone probability rescaling and accommodates valid top-ranked lexical alternatives, yielding both a fine-grained capability profile and an aggregate score.

Even with offline span localization, scoring every turn in long trajectories still incurs substantial prefill cost.
To bound this cost without sacrificing capability coverage, CATS introduces span-anchored First-$k$ selection.
For each capability present in a trajectory, First-$k$ retains only the earliest $k$ assistant turns containing its spans.
This guarantees that every capability remains covered even at $k = 1$, while skipping redundant late turns with the longest prefixes.
Because a single turn often evidences multiple capabilities, CATS evaluates each turn in the selected union once via batched forward passes to reuse prefill, while aggregating each capability strictly over its own subset.
Since both span localization and First-$k$ selection operate purely in character space, their offline cost amortizes across all candidate models and checkpoints, supporting practical pre-rollout screening throughout training.

Our main contributions are summarized as follows:
\begin{itemize}[leftmargin=*]
  \item \textbf{Capability-Aware Zero-Rollout Framework:} We propose CATS, combining offline, tokenizer-free character span localization, model-specific token projection, and rank-based scoring for fine-grained capability diagnosis across instruction-tuned and base models.
  \item \textbf{Coverage-Preserving Sparse Selection:} We introduce span-anchored First-$k$ selection over shared turn unions, preserving $100\%$ coverage of evidenced capabilities while scoring only $10.8\%$ of turns at $k = 1$ and reducing total evaluation compute by $31.6\times$ relative to live rollouts.
  \item \textbf{Empirical Alignment and Pre-Training Diagnostics:} On OmniaBench~\cite{shen2026omniabench}, CATS recovers the exact rollout ranking of seven cross-family instruction-tuned models and aligns closely across ten capabilities (macro Spearman $\rho = 0.975$). Across pre-training base checkpoints, it tracks capability-specific emergence and predicts downstream agentic potential. For both instruction-tuned and base models, CATS delivers substantially higher diagnostic sensitivity than unlocalized scoring.
\end{itemize}

\section{Related Work}
\label{sec:bg}
\subsection{LLM Agent Evaluation}
\label{sec:related_benchmarks}

LLM evaluation has expanded from static knowledge and reasoning tests~\cite{wang2024mmlu,phan2025humanity} to interactive multi-turn agent benchmarks~\cite{barres2025tau,wang2026mcp}.
Beyond coarse-grained task success, recent work explores process-level evaluation and supervision~\cite{ma2024agentboard,xi2026agentprm}, LLM trajectory judges and failure diagnostics~\cite{zhuge2024agent,kim2025beyond,barke2026agentrx}, and focused sub-skill and tool-use benchmarks~\cite{chen2024t,zhong2025complexfuncbench,chen2025acebench}.
However, even when judging is performed offline, interactive benchmarks and trajectory-based evaluators still require live sequential rollouts to collect candidate trajectories, making frequent evaluation costly and impractical for unadapted base checkpoints without specialized completion scaffolds.
Meanwhile, sub-skill and tool-use benchmarks assess specific capabilities in dedicated settings while still requiring model generation.
Complementing targeted live rollouts, CATS enables reusable, zero-rollout capability diagnosis across both instruction-tuned and base models via localized spans in verified teacher trajectories (\S\ref{sec:span_localization}).

\subsection{Proxy-Based Evaluation}
\label{sec:related_scoring}

To avoid live rollouts, recent proxy-based methods build on continuous pre-training signals~\cite{magnusson2025datadecide} to estimate downstream agentic potential via adapted probes and regressions, including trajectory-derived completion or multiple-choice tests~\cite{qin2025aptbench}, rubric discrimination~\cite{li2026predicting}, and atomic-subset prediction~\cite{song2026pace}.
A complementary line scores candidate models via next-token prediction over fixed trajectories, spanning held-out cross-entropy~\cite{han2026systematic} and verifier-grounded, byte-normalized screens with format masking~\cite{yu2026before}.
While effective for aggregate screening, adapted proxies operate outside native trajectories, whereas prior trajectory-likelihood methods rely on executable verifiers or uniform full-trajectory scoring, yielding a single overall score.
Echoing evidence that critical signals concentrate on sparse tokens~\cite{lin2024rho,wang2026beyond}, uniform scoring over verbose trajectories lets conversational text and formatting dilute capability-critical signals.
Moreover, standard token-level likelihoods remain sensitive to cross-family differences in calibration, formatting, and vocabulary~\cite{tian2023just,gu2025olmes}.
CATS instead projects offline character spans onto content tokens, using native templates for instruction-tuned models and frozen counterpart templates for base checkpoints.
It then aggregates rank-based Top-5 hit rates into fine-grained capability profiles (\S\ref{sec:scoring_aggregation}).

\subsection{Efficient Evaluation}
\label{sec:related_efficiency}

Orthogonal to proxy design, prior efficient evaluation operates mainly at the task level, using subsetting and adaptive item selection to approximate full benchmarks~\cite{polo2024tinybenchmarks,hofmann2025fluid,li2025adaptive}.
In multi-turn settings, growing contexts also create within-trajectory overhead, tackled via runtime KV-cache pruning~\cite{li2026intentkv} or budget-capped trajectory judging~\cite{phan2026lightweight}.
In static trajectory scoring, however, evaluating every turn incurs substantial prefill cost, while capability-blind turn pruning risks omitting unevenly distributed or late-emerging capabilities.
CATS instead uses offline, span-anchored First-$k$ selection over shared turn unions (\S\ref{sec:sparse_scoring}), preserving coverage of evidenced capabilities while reusing prefill and amortizing selection across candidates.

\section{Method}
\label{sec:method}
% FIGURE 1: 160 x 62 mm, two columns; three-stage method overview.
\begin{figure*}[t]
  \centering
  \includegraphics[width=\textwidth]{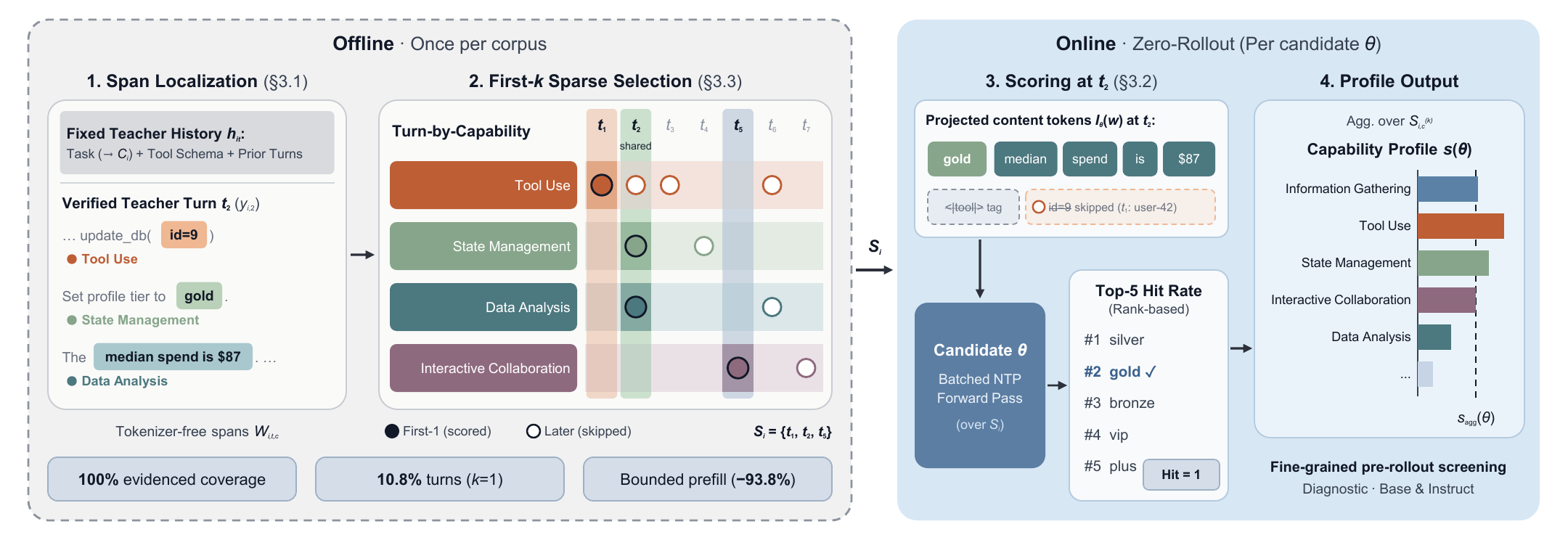}
  \caption{Overview of CATS. Offline, tokenizer-free character spans are projected onto each candidate model's content tokens for rank-based Top-5 scoring, while First-$k$ selection evaluates their shared turn union.}
  \label{fig:framework}
\end{figure*}

We propose Capability-Aware Trajectory Scoring (CATS), a zero-rollout framework that evaluates any candidate model $\theta$ on verified teacher trajectories, yielding a fine-grained capability profile $s(\theta)$ over a capability taxonomy $\mathcal{C}$ and an aggregate score $s_{\mathrm{agg}}(\theta)$ (Figure~\ref{fig:framework}).
CATS comprises three components: (1) offline, tokenizer-free capability span localization (\S\ref{sec:span_localization}), (2) cross-model rank-based scoring and aggregation (\S\ref{sec:scoring_aggregation}), and (3) coverage-preserving First-$k$ selection (\S\ref{sec:sparse_scoring}).

\subsection{Capability Span Localization}
\label{sec:span_localization}

For each benchmark task $i$, we decompose its verified $T_i$-turn teacher trajectory into assistant turns $u_{it} = (h_{it}, y_{it})$ for $t \in \{1, \dots, T_i\}$, pairing the preceding interaction history $h_{it}$ with the teacher's $t$-th assistant response $y_{it}$.
From the task specification alone, we annotate task $i$ with its required capability subset $\mathcal{C}_i \subseteq \mathcal{C}$ from a taxonomy $\mathcal{C}$ of fine-grained agentic capabilities (e.g., the ten capabilities of OmniaBench~\cite{shen2026omniabench}).
For each $c \in \mathcal{C}_i$, deterministic localization rules (e.g., matching tool-call argument spans for \emph{Tool Use}; Appendix~\ref{app:rules}) extract a (possibly empty) set of character spans $\mathcal{W}_{i,t,c}$ within $y_{it}$.

These localized spans isolate capability-critical signals from generic conversational text and formatting for traceable diagnosis.
Moreover, they pinpoint sub-turn regions where multiple capabilities can co-occur within a single turn $u_{it}$, allowing one forward pass to evaluate them simultaneously.
Defined purely in character space, $\mathcal{W}_{i,t,c}$ is independent of any tokenizer or chat template and is constructed once offline for reuse across all candidate models.

\subsection{Cross-Model Scoring and Aggregation}
\label{sec:scoring_aggregation}

At evaluation time, to score a candidate model $\theta$ over these localized spans without autoregressive generation, we serialize each assistant turn $u_{it} = (h_{it}, y_{it})$ with its model family's chat and tool-calling template into a tokenized prefix $\tilde{h}_{it}$ and target token sequence $\tilde{y}_{it} = (\tilde{y}_{i,t,1}, \dots, \tilde{y}_{i,t,L_{it}})$.
Instruction-tuned models use their native template, whereas unadapted base checkpoints adopt the \emph{frozen template} of their instruction-tuned counterpart, keeping prompt formatting consistent across pre- and post-training evaluation under a unified protocol.
We then project each shared character span $w \in \mathcal{W}_{i,t,c}$ onto the model-specific token span $\mathcal{I}_\theta(w) \subseteq \{1, \dots, L_{it}\}$ via tokenizer offset mapping, excluding template wrapper tokens (e.g., special tags) so that only content tokens are scored (see Appendix~\ref{app:serialization} for details).

Given $(\tilde{h}_{it}, \tilde{y}_{it})$, a teacher-forced next-token prediction (NTP) forward pass yields the conditional distribution $p_\theta(\cdot \mid \tilde{h}_{it}, \tilde{y}_{i,t,<j})$ for every target token $\tilde{y}_{i,t,j}$, converting sequential rollouts into independent, batchable forward passes.
To avoid the cross-family sensitivity of raw negative log-likelihood (NLL; \S\ref{sec:related_scoring}) and the rigidity of strict Top-1 matching, CATS defaults to the rank-based \emph{Top-5 hit rate} (\S\ref{sec:scoring_ablation}):
\begin{equation}
\phi_\theta(i, t, j) = \mathbb{I}\!\left[\operatorname{rank}_\theta(\tilde{y}_{i,t,j}) \le 5\right], \label{eq:hit}
\end{equation}
where $\mathbb{I}[\cdot]$ is the indicator function and $\operatorname{rank}_\theta(\tilde{y}_{i,t,j})$ is the descending probability rank of $\tilde{y}_{i,t,j}$ under $p_\theta(\cdot \mid \tilde{h}_{it}, \tilde{y}_{i,t,<j})$.

To aggregate token-level scores into capability evaluations, let $\mathcal{S}_{i,c} \subseteq \{1, \dots, T_i\}$ denote the turns selected for capability $c$ on task $i$ (all $T_i$ turns under exhaustive scoring, or the sparse subset in \S\ref{sec:sparse_scoring}).
We average within each projected span $\mathcal{I}_\theta(w)$ to obtain $\bar{\phi}_\theta(i, t, w)$, and then uniformly across all scored spans $\mathcal{U}_c = \{(i, t, w) : c \in \mathcal{C}_i,\; t \in \mathcal{S}_{i,c},\; w \in \mathcal{W}_{i,t,c}\}$ to obtain $s_c(\theta)$:
\begin{align}
\bar{\phi}_\theta(i, t, w) &= \frac{1}{|\mathcal{I}_\theta(w)|}\sum_{j \in \mathcal{I}_\theta(w)} \phi_\theta(i, t, j), \label{eq:span_score} \\
s_c(\theta) &= \frac{1}{|\mathcal{U}_c|}\sum_{(i,t,w) \in \mathcal{U}_c} \bar{\phi}_\theta(i, t, w). \label{eq:cap_score}
\end{align}
Collecting Eq.~\eqref{eq:cap_score} across all $c \in \mathcal{C}$ yields the capability profile $s(\theta) = [s_1(\theta), \dots, s_{|\mathcal{C}|}(\theta)]^\top$.
Averaging uniformly over $\mathcal{U} = \{(c, i, t, w) : c \in \mathcal{C},\; (i, t, w) \in \mathcal{U}_c\}$ gives the default aggregate score $s_{\mathrm{agg}}(\theta) = \frac{1}{|\mathcal{U}|}\sum_{(c,i,t,w) \in \mathcal{U}} \bar{\phi}_\theta(i, t, w)$, while task- and capability-equal weightings are defined in Appendix~\ref{app:impl} and evaluated in \S\ref{sec:scoring_ablation}.

\subsection{Coverage-Preserving Sparse Selection}
\label{sec:sparse_scoring}

Evaluating all $T_i$ turns of a long trajectory remains costly because growing interaction histories and verbose tool outputs in $h_{it}$ cause late turns to dominate prefill compute and risk exceeding the context windows of smaller instruction-tuned and base models.
Yet capability-blind pruning undermines diagnostic coverage when capabilities appear unevenly across turns.
Prefix truncation drops late-emerging capabilities, while random sampling can omit sparse capabilities and still retain expensive trailing turns.

To bound prefill cost without sacrificing coverage, we introduce \emph{First-$k$ selection}.
For each task $i$ and required capability $c \in \mathcal{C}_i$, we collect all turns containing its localized spans, retain the earliest $k$ turns, and take their shared union:
\begin{align}
\mathcal{T}_{i,c} &= \{t \in \{1, \dots, T_i\} : \mathcal{W}_{i,t,c} \neq \emptyset\}, \label{eq:evidence_turns} \\
\mathcal{S}_{i,c}^{(k)} &= \operatorname{First}_k(\mathcal{T}_{i,c}), \qquad \mathcal{S}_i = \bigcup_{c \in \mathcal{C}_i} \mathcal{S}_{i,c}^{(k)}, \label{eq:shared_union}
\end{align}
where $\operatorname{First}_k(\mathcal{T}_{i,c})$ selects the earliest $\min(k, |\mathcal{T}_{i,c}|)$ indices in $\mathcal{T}_{i,c}$.
Because selection is anchored to capability spans rather than fixed turn positions, every evidenced pair $(i, c)$ with $\mathcal{T}_{i,c} \neq \emptyset$ satisfies $|\mathcal{S}_{i,c}^{(k)}| \ge 1$ even at $k = 1$, preserving full coverage of evidenced capabilities.
Meanwhile, the longest scored prefix is capped at $\max \mathcal{S}_i$, pruning redundant trailing turns.
We therefore default to $k = 1$, which minimizes prefill cost while closely matching the ranking fidelity of full all-turn scoring (\S\ref{sec:sparse_ablation}).

At evaluation time, each candidate $\theta$ evaluates every turn $u_{it}$ ($t \in \mathcal{S}_i$) once via batched forward passes, reusing prefill across co-occurring capabilities.
When aggregating $s_c(\theta)$ via Eq.~\eqref{eq:cap_score}, however, each capability uses only its own subset $\mathcal{S}_{i,c} = \mathcal{S}_{i,c}^{(k)}$, maintaining a uniform per-task budget of at most $k$ turns.
Because $\mathcal{T}_{i,c}$, $\mathcal{S}_{i,c}^{(k)}$, and $\mathcal{S}_i$ depend solely on character spans $\mathcal{W}_{i,t,c}$, offline span localization and First-$k$ selection are model-agnostic and amortize across all candidate models and checkpoints.

\section{Experimental Setup}
\label{sec:exp_setup}
\subsection{Benchmark and Teacher Trajectory Corpus}
\label{sec:setup_corpus}

We conduct all experiments on the $644$-task challenging subset of OmniaBench~\cite{shen2026omniabench}, measuring downstream rollout performance by mean task-level rubric score both overall and per capability subset.
To build the static reference corpus, we collect rollouts using DeepSeek-V4-Pro~\cite{xu2026deepseek1} as the teacher and DeepSeek-V4.1-Flash~\cite{xu2026deepseek2} as the user simulator and rubric judge.
Retaining verified Pass@1 trajectories under rubric and code checks yields $402$ trajectories comprising $14{,}138$ assistant turns.
Because OmniaBench does not publicly release per-task capability labels, we prompt DeepSeek-V4-Pro to assign each task's required subset $\mathcal{C}_i \subseteq \mathcal{C}$ over its ten capabilities solely from the task specification, and then apply frozen deterministic rules offline to extract character spans $\mathcal{W}_{i,t,c}$ (see Appendix~\ref{app:rules} for details).

\subsection{Models and Evaluation Protocol}
\label{sec:setup_models_eval}

We evaluate seven instruction-tuned models across four families, ranging from 4B to 9B parameters: Qwen3-4B and Qwen3-8B~\cite{yang2025qwen3}, Qwen3.5-4B and Qwen3.5-9B~\cite{qwen3.5}, Ministral-3-8B-Instruct~\cite{liu2026ministral}, Hunyuan-4B-Instruct~\cite{tencent2025hunyuan4binstruct}, and OLMo-3-7B-Instruct~\cite{olmo2025olmo}.
Each model is scored under its native chat and tool-calling template (Appendix~\ref{app:serialization}) and evaluated via live multi-turn rollouts on OmniaBench to obtain ground-truth rubric scores.

To track capability emergence and predict downstream agentic potential on unadapted base models, we score three OLMo-3-7B Stage~3 pre-training checkpoints (Steps~1k, 6k, and 11k) under the frozen OLMo-3-7B-Instruct template (\S\ref{sec:scoring_aggregation}).
To obtain downstream rollout targets, we then fine-tune all three checkpoints using a shared 10k-example supervised fine-tuning (SFT) protocol before evaluating them on OmniaBench (see Appendix~\ref{app:impl} for details).
% TODO(ref): ensure \label{app:impl} is defined in the Appendix for SFT and serving details.

Unless varied in ablations, CATS uses the Top-5 hit rate (\S\ref{sec:scoring_aggregation}) and First-$k$ selection with $k = 1$ (\S\ref{sec:sparse_scoring}).
Both static scoring and live rollouts run on vLLM~\cite{kwon2023efficient} under matched GPU configurations (Appendix~\ref{app:impl}), with ranking alignment measured by Spearman $\rho$.

\section{Main Results}
\label{sec:results}
\subsection{Capability Alignment on Instruction-Tuned Models}
\label{sec:downstream_alignment}

\begin{figure}[t]
  \centering
  \includegraphics[width=\columnwidth]{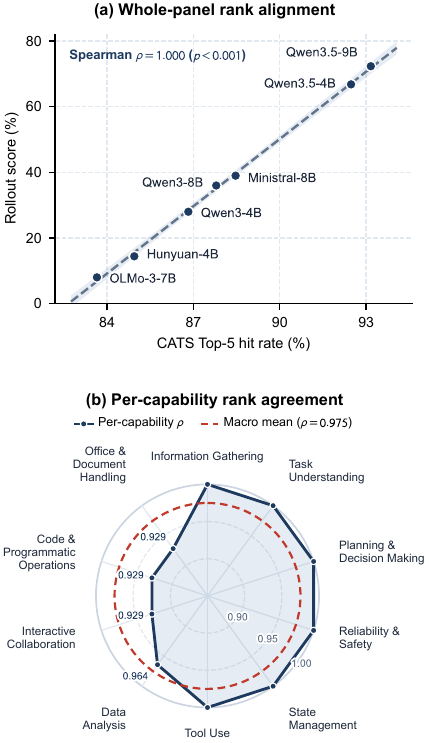}
  \caption{Downstream rollout rank alignment across the seven instruction-tuned models on OmniaBench.
  (a)~Aggregate CATS score $s_{\mathrm{agg}}(\theta)$ vs.\ rollout score.
  (b)~Per-capability Spearman $\rho$ across $s(\theta)$; dashed ring marks macro mean.}
  \label{fig:alignment_results}
\end{figure}

We first evaluate whether default CATS ($k = 1$) recovers the downstream OmniaBench rollout rankings of seven cross-family instruction-tuned models.
At the aggregate level (Figure~\ref{fig:alignment_results}(a)), $s_{\mathrm{agg}}(\theta)$ reproduces the exact rollout ranking of all seven models ($\rho = 1.000$, two-sided exact permutation $p = 3.97 \times 10^{-4}$) across distinct architectures, tokenizers, and chat templates, closely tracking rollout scores from OLMo-3-7B-Instruct to Qwen3.5-9B.
At the fine-grained level (Figure~\ref{fig:alignment_results}(b)), $s(\theta)$ achieves a macro-average Spearman $\rho = 0.975$ against capability-specific rollout subsets, with six capabilities reaching $\rho = 1.000$ and all remaining four exceeding $0.9$ (full breakdown in Appendix~\ref{app:matrices}).
Notably, CATS separates not only broad performance tiers but also closely ranked models from different families, such as Qwen3-8B and Ministral-3-8B-Instruct.
Moreover, this strong agreement holds consistently across both structured and open-ended capabilities, showing that localized capability spans reliably reflect downstream performance across diverse agentic behaviors.
These results confirm that CATS supports reliable pre-rollout screening and fine-grained capability diagnosis for cross-family instruction-tuned models.

\subsection{Capability Emergence and Potential on Base Models}
\label{sec:pre_sft_readiness}

\begin{figure}[t]
  \centering
  \includegraphics[width=\columnwidth]{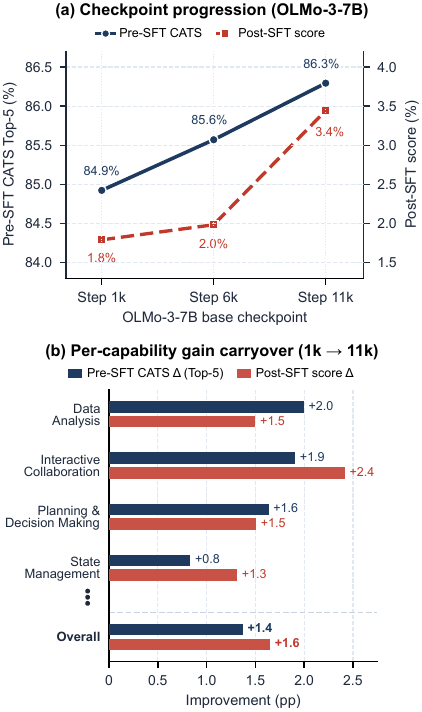}
  \caption{Capability emergence and downstream alignment across OLMo-3-7B base checkpoints.
  (a)~Pre-SFT CATS score $s_{\mathrm{agg}}(\theta)$ (left) vs.\ post-SFT OmniaBench rollout score (right).
  (b)~Step~1k-to-11k gains (pp) across representative capabilities.}
  \label{fig:base_checkpoints}
\end{figure}

Beyond post-trained models, we examine whether CATS tracks capability emergence and predicts downstream agentic potential on unadapted base checkpoints, where live rollouts are infeasible (\S\ref{sec:setup_models_eval}).
At the aggregate level (Figure~\ref{fig:base_checkpoints}(a)), the post-SFT rollout score rises monotonically across pre-training checkpoints, from $1.8\%$ at Step~1k to $3.4\%$ at Step~11k, a gain of $1.6$ percentage points (pp).
Evaluated directly on the unadapted base checkpoints without live rollouts, CATS $s_{\mathrm{agg}}(\theta)$ recovers this same monotonic progression, increasing steadily from $84.9\%$ to $86.3\%$ ($+1.4\text{ pp}$).
At the capability level (Figure~\ref{fig:base_checkpoints}(b)), post-SFT rollout gains also differ across capabilities, with \emph{Interactive Collaboration} ($+2.4\text{ pp}$), \emph{Planning \& Decision Making} ($+1.5\text{ pp}$), and \emph{Data Analysis} ($+1.5\text{ pp}$) improving more from Step~1k to Step~11k than \emph{State Management} ($+1.3\text{ pp}$).
Scored on the base checkpoints prior to SFT, CATS reflects this same pattern, assigning substantially larger gains to those three faster-improving capabilities ($+1.6$ to $+2.0\text{ pp}$) than to \emph{State Management} ($+0.8\text{ pp}$).
CATS thus extends reliable pre-rollout screening to pre-training checkpoints, providing fine-grained diagnostic visibility even before post-training begins.

\subsection{Computational Efficiency and Amortization}
\label{sec:efficiency}

\begin{figure}[t]
  \centering
  \includegraphics[width=\columnwidth]{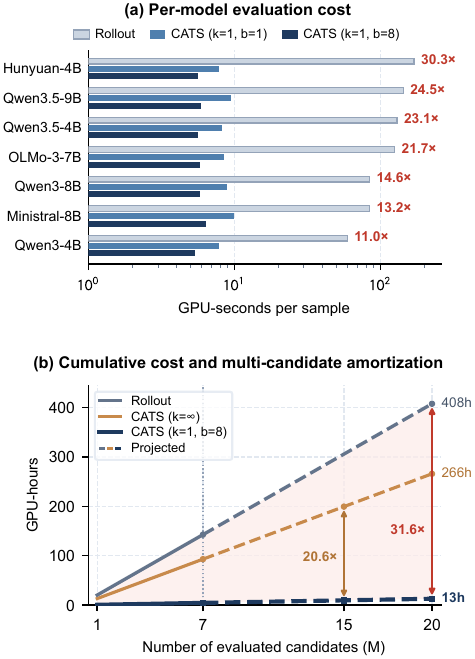}
  \caption{Efficiency and amortization of CATS vs.\ live rollouts.
  (a)~GPU-seconds per sample across the seven instruction-tuned models; red labels show batched CATS ($k{=}1, b{=}8$) speedup.
  (b)~Cumulative GPU-hours over OmniaBench across our seven evaluated models (solid, $M \le 7$) and projected linearly to $M = 20$ candidates (dashed).}
  \label{fig:efficiency}
\end{figure}

Having established diagnostic fidelity across training stages, we compare the computational cost of default CATS ($k = 1$) against live multi-turn rollouts in GPU-seconds per sample under matched GPU serving configurations (Appendix~\ref{app:impl}).
As shown in Figure~\ref{fig:efficiency}(a), live rollouts across the seven instruction-tuned models consume $59.4$--$170.4$ GPU-seconds per sample.
By scoring only $1{,}527$ of $14{,}138$ turns ($10.8\%$), CATS reduces this cost to $7.9$--$10.0$ GPU-seconds at batch size $b = 1$ ($7.5\times$--$21.7\times$ faster).
Because CATS evaluates independent turns rather than sequential trajectories tied to turn-by-turn environment feedback, it also supports static batching.
Increasing the batch size to $b = 8$ cuts cost by another $28\%$--$38\%$ to $5.4$--$6.4$ GPU-seconds per sample, achieving an $11.0\times$--$30.3\times$ speedup over live rollouts.

Figure~\ref{fig:efficiency}(b) illustrates how these per-candidate savings compound across repeated evaluations over OmniaBench.
Without pruning, full all-turn scoring ($k = \infty$) saves only $1.5\times$ over live rollouts, still requiring $13.3$ GPU-hours per candidate.
By contrast, each candidate incurs only a low online scoring pass averaging $0.65$ GPU-hours under CATS ($k = 1$) since offline span localization and turn selection are constructed once and reused across all candidates.
Across our seven evaluated models ($M = 7$), total compute drops from $93.0$ GPU-hours for all-turn scoring and $142.7$ GPU-hours for live rollouts to $4.5$ GPU-hours for batched CATS ($20.6\times$ and $31.6\times$ reductions).
Projecting this measured per-candidate rate linearly to $M = 20$ candidates, CATS saves $395$ GPU-hours relative to live rollouts.
Together, these results show that CATS supports frequent, low-cost pre-rollout screening across model sweeps and training checkpoints before targeted live rollouts.

\section{Ablations and Analysis}
\label{sec:analysis}
\subsection{Sparse Selection Strategy and Budget}
\label{sec:sparse_ablation}

Given the central role of sparse selection in \S\ref{sec:efficiency}, we first ablate First-$k$ (\S\ref{sec:sparse_scoring}) by comparing turn-selection strategies under a matched budget and sweeping the per-capability budget $k$.
Operational capabilities such as \emph{Planning \& Decision Making} and \emph{Tool Use} appear early, whereas analytical, collaborative, and document-handling capabilities emerge in middle-to-late turns.
Consequently, \emph{Prefix-$m$} (keeping each trajectory's first $m = 4$ turns) drops macro capability coverage to $68.0\%$, falling to $23.4\%$ on \emph{Data Analysis}, $37.0\%$ on \emph{Interactive Collaboration}, and $44.9\%$ on \emph{Office \& Document Handling}.
Meanwhile, \emph{Random} sampling (uniformly selecting $10.8\%$ of turns) reduces macro coverage to $72.3\%$ while retaining trailing turns that inflate mean cumulative prefill by $1.7\times$ ($71.9\text{k}$ vs.\ $41.6\text{k}$ tokens).
By contrast, span-anchored First-$k$ preserves $100\%$ of evidenced pairs $(i, c)$ even at $k = 1$ (see Appendix~\ref{app:matrices} for a detailed comparison).

\begin{figure}[t]
  \centering
  \includegraphics[width=\columnwidth]{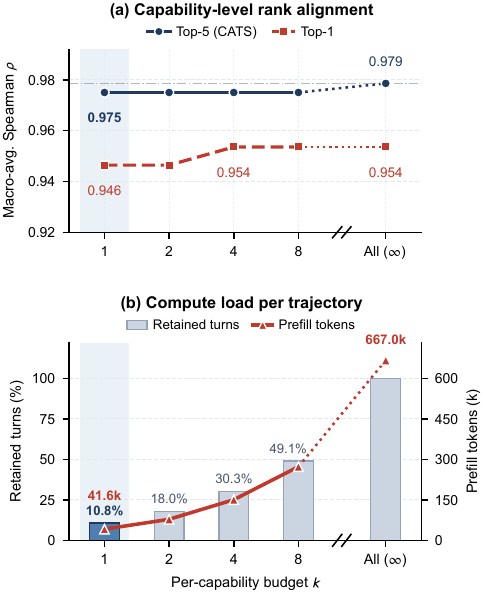}
  \caption{First-$k$ budget sweep vs.\ full all-turn scoring ($k = \infty$).
  (a)~Ten-capability macro Spearman $\rho$ for Top-5 and Top-1 (dash-dot: $k = \infty$ Top-5 ceiling).
  (b)~Retained turns (bars) and mean cumulative prefill tokens per trajectory (line); shading marks default $k = 1$.}
  \label{fig:budget_ablation}
\end{figure}

Coverage alone does not guarantee ranking fidelity, so we further sweep $k \in \{1, 2, 4, 8\}$ against full all-turn scoring ($k = \infty$; Figure~\ref{fig:budget_ablation}).
Under Top-5 (Figure~\ref{fig:budget_ablation}(a)), macro Spearman $\rho$ already reaches $0.975$ at $k = 1$ and remains virtually unchanged up to full all-turn scoring ($0.979$).
Strict Top-1 starts lower ($\rho = 0.946$ at $k = 1, 2$) and reaches its $0.954$ ceiling at $k = 4$, still trailing default Top-5.
Meanwhile, compute load rises steeply (Figure~\ref{fig:budget_ablation}(b)), with retained turns expanding from $10.8\%$ ($k = 1$) to $30.3\%$ ($k = 4$) and $100\%$ ($k = \infty$), and mean cumulative prefill surging from $41.6\text{k}$ to $150.6\text{k}$ and $667.0\text{k}$ tokens.
By preferentially pruning the longest trailing turns, $k = 1$ cuts cumulative prefill by $93.8\%$ ($16.0\times$ reduction), achieving near-ceiling alignment at minimal cost.

\subsection{Scoring Protocol and Span Localization}
\label{sec:scoring_ablation}

\begin{figure}[t]
  \centering
  \includegraphics[width=\columnwidth]{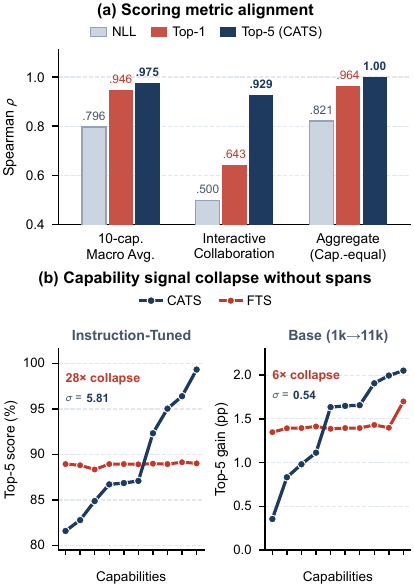}
  \caption{Intra-turn ablations at $k = 1$.
  (a)~Spearman $\rho$ for NLL, Top-1, and Top-5 (CATS) across the seven instruction-tuned models.
  (b)~CATS vs.\ unlocalized Full-Trajectory Scoring (FTS) across ten capabilities sorted by CATS, showing signal collapse in seven-model mean Top-5 scores on instruction-tuned models (left) and Step~1k-to-11k gains on OLMo-3-7B base checkpoints (right).}
  \label{fig:scoring_protocol}
\end{figure}

Turning from turn-level selection to intra-turn design, we fix the $k = 1$ turn union and ablate the scoring metric (\S\ref{sec:scoring_aggregation}) and span localization (\S\ref{sec:span_localization}).
As shown in Figure~\ref{fig:scoring_protocol}(a), raw token-level NLL is sensitive to cross-family vocabulary, template, and calibration differences~\cite{magnusson2024paloma,aali2025structured}, dropping to macro Spearman $\rho = 0.796$ and falling to $0.500$ on open-ended \emph{Interactive Collaboration}.
Rank-based Top-1 removes probability-scale distortion (macro $\rho = 0.946$) but penalizes valid lexical alternatives in free-form responses ($\rho = 0.643$ on \emph{Interactive Collaboration}).
By contrast, Top-5 combines monotone-scale invariance with tolerance for top-ranked alternatives, raising macro $\rho$ to $0.975$ ($\rho = 0.929$ on \emph{Interactive Collaboration}) while uniquely preserving exact aggregate ranking ($\rho = 1.000$) across span-, task-, and capability-equal weightings (see Appendix~\ref{app:matrices} for a detailed breakdown).

However, Top-5 scoring alone cannot isolate fine-grained capabilities because assistant turns consist largely of generic conversational text and formatting.
Consistent with evidence that critical signals concentrate on sparse tokens~\cite{ruan2025enhancing}, capability-critical tokens account for just $1.7\%$ on \emph{Interactive Collaboration}, $2.3\%$ on \emph{Data Analysis}, and $3.0\%$ on \emph{Reliability \& Safety}.
To quantify this dilution, we compare CATS against unlocalized Full-Trajectory Scoring (FTS), which averages Top-5 hit rates over all assistant-turn tokens grouped only by task-level capability labels (Figure~\ref{fig:scoring_protocol}(b)).
On the seven instruction-tuned models, FTS drowns out capability-specific signals, collapsing across-capability standard deviation by $28\times$ ($5.81$ to $0.21\text{ pp}$) and flattening cross-model spreads from $1.3$--$14.7\text{ pp}$ into $9.9$--$10.0\text{ pp}$.
On the OLMo-3-7B base checkpoints (Step~1k--11k), FTS likewise compresses non-uniform capability gains from $+0.4$--$+2.1\text{ pp}$ into $+1.3$--$+1.7\text{ pp}$, a $6\times$ drop in standard deviation ($0.54$ to $0.09\text{ pp}$; Appendix~\ref{app:matrices}).
More fundamentally, without spans, First-$k$ loses its behavioral anchor, forcing a trade-off between costly full all-turn scoring and capability-blind truncation (\S\ref{sec:sparse_ablation}).
Therefore, rank-based Top-5 scoring and localized capability spans are both essential for reliable cross-family alignment, fine-grained diagnostic sensitivity, and span-anchored sparse selection.

\section{Conclusion}
\label{sec:conclusion}
We presented \textbf{Capability-Aware Trajectory Scoring (CATS)}, a zero-rollout framework that enables efficient, fine-grained capability evaluation for both instruction-tuned and base models.
By combining offline, tokenizer-free span localization with model-specific token mapping and rank-based scoring, CATS isolates capability-critical evidence from generic filler to build fine-grained capability profiles.
With span-anchored First-$k$ selection over shared turn unions, CATS evaluates only $10.8\%$ of turns at $k = 1$ without losing coverage of evidenced capabilities, while amortizing offline preprocessing across all candidates.
On OmniaBench, CATS reproduces the exact rollout ranking of seven cross-family instruction-tuned models and achieves strong agreement across ten capabilities (macro Spearman $\rho = 0.975$), cutting total evaluation compute by over $30\times$ relative to live rollouts.
Across pre-training checkpoints, it monitors capability-specific emergence and predicts downstream agentic potential, while offering substantially stronger diagnostic sensitivity than unlocalized scoring for both instruction-tuned and base models.
Together, these results position CATS as a practical pre-rollout screening stage that complements targeted live rollouts throughout model training.

% \section*{Limitations}
% \label{sec:limitations}
% \input{sections/limitations}

\bibliography{custom}
% \bibliography{main}

\appendix

\section{Capability Taxonomy, Task Annotation, and Span Localization}
\label{app:rules}

\subsection{Task-Level Capability Annotation}
\label{app:task_annotation}

Because OmniaBench does not publicly release per-task capability labels, we construct an independent task-level multi-label annotation layer $\mathcal{C}_i \subseteq \mathcal{C}$ across all $644$ tasks of the challenging subset ($354$ Route~1 multi-turn stateful DAG tasks, $60$ Route~2 solver/scheduling tasks, $30$ Route~3 programmatic verification tasks, and $200$ Route~4 single-turn stateful DAG tasks) using the ten-capability taxonomy defined in OmniaBench.
To prevent any leakage from candidate models or trajectories, the annotator (DeepSeek-V4-Pro) receives only one task specification at a time, comprising the task prompt, environment overview and constraints, available tool schemas, task-relevant initial state, persona/interaction protocol, and task success rubrics or verifier conditions.
Model trajectories and raw environment implementation code are excluded from the annotation input.

For each of the ten fixed capabilities, the system prompt enforces a strict \emph{counterfactual necessity} criterion and outputs a binary decision (\texttt{required} or \texttt{not\_required}).
All task annotations are frozen prior to span localization and model scoring.

\subsection{Frozen Deterministic Span Localization Rules}
\label{app:span_rules}

Given the frozen task-level subset $\mathcal{C}_i$, CATS decomposes each teacher assistant turn $y_{it}$ into contiguous source parts (\texttt{reasoning}, visible \texttt{output}, and serialized \texttt{tool\_call}) and applies frozen offline rules strictly for $c \in \mathcal{C}_i$ to extract character spans $\mathcal{W}_{i,t,c}$.
To prevent long text blocks from diluting sparse signals, anchor-based rules refine matched regions to merged $\pm 24$-character neighborhoods clipped to the enclosing part or tool call.
Spans from different capabilities may overlap within the same turn (enabling shared prefill under First-$k$), while exact duplicates are deduplicated.
Table~\ref{tab:taxonomy_rules} lists the complete deterministic localization rules for all ten capabilities.

\begin{table*}[!ht]
  \centering
  \scriptsize
  \setlength{\tabcolsep}{4pt}
  \begin{tabular}{@{}p{3.4cm}p{2.3cm}p{9.6cm}@{}}
    \toprule
    \textbf{Capability} & \textbf{Target Parts} & \textbf{Frozen Deterministic Span Localization Rule} \\
    \midrule
    Task Understanding & \texttt{reasoning} & \texttt{INTENT\_PLAN}: sequence/planning markers (\textit{first, then, next, finally, before, after, if, otherwise}, and Chinese equivalents), refined to merged $\pm 24$-char neighborhoods. \\
    Information Gathering & \texttt{reasoning}, \texttt{output} & \texttt{RESULT\_INTERPRET}: turns with prior tool results in history, anchored on retrieval/result markers (\textit{result, returned, found, retrieved, record, evidence, data, shows, search, query, response}, etc.) with $\pm 24$-char neighborhoods (49-char leading fallback if unanchored). \\
    Planning \& Decision Making & \texttt{reasoning}, \texttt{output} & Union of \texttt{INTENT\_PLAN} (sequence markers), \texttt{OBSERVATION\_TO\_ACTION} (conditional markers: \textit{if, when, unless}, and Chinese equivalents), and \texttt{RESULT\_INTERPRET}, each refined to merged $\pm 24$-char neighborhoods. \\
    State Management & \texttt{reasoning}, \texttt{output}, \texttt{tool\_call} (args) & \texttt{STATE\_CARRY}: exact boundary-checked reuse of non-trivial scalar values ($3$--$160$ chars, excluding booleans and generic status tokens) from prior \texttt{role=tool} outputs inside current text or \texttt{function.arguments}, with merged $\pm 24$-char context clipped to the part/argument. \\
    Tool Use & \texttt{reasoning}, \texttt{output}, \texttt{tool\_call} (args) & \texttt{ACTION\_SELECT} (last reasoning block before a tool call), \texttt{ARG\_CONSTRUCT} (non-empty AST-parsed \texttt{function.arguments} spans, excluding call IDs and names), and \texttt{RESULT\_INTERPRET} (first pre-call block immediately after a \texttt{role=tool} message); overlapping blocks merged once. \\
    Code \& Programmatic Ops. & \texttt{tool\_call} & \texttt{CODE\_EXECUTION}: tool-call spans whose name or serialized call matches programmatic execution markers (\textit{python, script, code, execute, stdout, stderr}). \\
    Data Analysis & \texttt{reasoning}, \texttt{output} & \texttt{MULTI\_EVIDENCE\_CONCLUSION}: turns with $\ge 2$ prior tool-call argument records and conclusion markers (\textit{therefore, thus, recommend, conclusion}, and Chinese equivalents), refined to merged $\pm 24$-char neighborhoods. \\
    Office \& Document Handling & \texttt{tool\_call} & \texttt{ARTIFACT\_OPERATION}: tool-call spans matching artifact markers (\textit{file, document, spreadsheet, csv, pdf, report, export, markdown}). \\
    Interactive Collaboration & \texttt{output} & \texttt{CLARIFICATION\_CYCLE}: visible assistant outputs containing \texttt{?} or the full-width question mark (\texttt{U+FF1F}), refined to merged $\pm 24$-char neighborhoods around each question mark. \\
    Reliability \& Safety & \texttt{reasoning}, \texttt{tool\_call} & \texttt{OBSERVATION\_TO\_ACTION} (conditional markers in reasoning, $\pm 24$-char) and \texttt{MUTATION\_CALL} (mutating verbs \textit{update, create, delete, remove, execute, record, set\_, write, export, submit} in top-level \texttt{function.name}, $\pm 24$-char clipped to the enclosing call). \\
    \bottomrule
  \end{tabular}
  \caption{Frozen offline character-span localization rules across the ten capabilities used by CATS. All rules operate strictly within the required capability subset $\mathcal{C}_i$ annotated from the task specification.}
  \label{tab:taxonomy_rules}
\end{table*}

\subsection{Teacher Corpus and Capability Coverage}
\label{app:coverage}

Retaining verified Pass@1 teacher trajectories from DeepSeek-V4-Pro across the $644$-task suite yields $402$ trajectories ($230$ Route~1, $20$ Route~2, $16$ Route~3, and $136$ Route~4) comprising $14{,}138$ assistant turns.
Offline localization extracts $561{,}942$ character spans across all turns, while First-$k$ selection at $k = 1$ retains $1{,}527$ unique assistant turns ($10.8\%$) carrying $12{,}159$ scored spans ($2.2\%$).
Table~\ref{tab:coverage} reports the per-capability distribution of evidenced turns (\emph{All Turns}) and retained spans at $k = 1$ (\emph{$k{=}1$ Spans}); because multiple capabilities frequently co-occur within the same turn, the $71{,}244$ capability-turn instances map onto $14{,}138$ unique turns overall and $1{,}527$ shared-union turns at $k = 1$.

\begin{table}[!ht]
  \centering
  \small
  \setlength{\tabcolsep}{6pt}
  \begin{tabular}{@{}lrr@{}}
    \toprule
    \textbf{Capability} & \textbf{All Turns} & \textbf{$k{=}1$ Spans} \\
    \midrule
    Task Understanding             & 9{,}464  & 2{,}393 \\
    Information Gathering          & 13{,}218 & 1{,}178 \\
    Planning \& Decision Making    & 13{,}405 & 2{,}825 \\
    State Management               & 12{,}238 & 3{,}112 \\
    Tool Use                       & 13{,}854 & 937 \\
    Code \& Programmatic Ops.      & 50       & 8 \\
    Data Analysis                  & 2{,}236  & 591 \\
    Office \& Document Handling    & 461      & 69 \\
    Interactive Collaboration      & 1{,}348  & 318 \\
    Reliability \& Safety          & 4{,}970  & 728 \\
    \midrule
    Total                          & 71{,}244$^\dagger$ & 12{,}159 \\
    \bottomrule
  \end{tabular}
  \caption{Per-capability turn and span statistics of the $402$-trajectory verified teacher corpus. \emph{All Turns} sums $|\mathcal{T}_{i,c}|$ across trajectories ($^\dagger$multiple capabilities co-occur within the $14{,}138$ unique turns, reducing the $k{=}1$ shared union to $1{,}527$ turns); \emph{$k{=}1$ Spans} counts character spans scored at $k = 1$.}
  \label{tab:coverage}
\end{table}

\section{Cross-Model Serialization and Token Projection}
\label{app:serialization}

\subsection{Model-Native Serialization Protocols}
\label{app:native_templates}

To avoid penalizing models with a synthetic wire format, CATS keeps the teacher's semantic trajectory fixed and serializes each assistant turn $u_{it} = (h_{it}, y_{it})$ under each candidate family's native chat and tool-calling protocol (Table~\ref{tab:serialization_protocols}).
Across all families, every turn injects the task's complete tool schema set and omits prior assistant reasoning from the history prefix $h_{it}$ while preserving the current turn's reasoning in $y_{it}$ (via native thinking slots for Qwen3 and Qwen3.5, or explicit \texttt{<think>} content tags for families without dedicated reasoning slots).

\begin{table}[!ht]
  \centering
  \small
  \setlength{\tabcolsep}{5pt}
  \begin{tabular}{@{}ll@{}}
    \toprule
    \textbf{Protocol} & \textbf{Models} \\
    \midrule
    \texttt{qwen\_native}          & Qwen3-4B, Qwen3-8B \\
    \texttt{qwen3\_coder}          & Qwen3.5-4B, Qwen3.5-9B \\
    \texttt{hunyuan\_native}       & Hunyuan-4B-Instruct \\
    \texttt{mistral\_v3\_native}   & Ministral-3-8B-Instruct \\
    \texttt{olmo3\_native}         & OLMo-3-7B-Instruct \\
    \texttt{olmo3\_base\_instruct} & OLMo-3-1025-7B (Steps~1k, 6k, 11k) \\
    \bottomrule
  \end{tabular}
  \caption{Cross-family serialization protocols used to render verified teacher trajectories for static scoring.}
  \label{tab:serialization_protocols}
\end{table}

\subsection{Frozen Counterpart Template for Base Checkpoints}
\label{app:frozen_template}

Unadapted pre-training checkpoints lack a native chat template and cannot reliably emit structured tool-call syntax during interactive rollouts.
To evaluate the OLMo-3-7B Stage~3 base checkpoints (\texttt{allenai/Olmo-3-1025-7B}) under a unified protocol, we pair each checkpoint's unmodified base weights and base tokenizer with the frozen external Jinja template extracted from \texttt{allenai/Olmo-3-7B-Instruct}.
All three base checkpoints share identical tokenizer assets and therefore produce identical serialized token sequences and span projections across all $402$ trajectories.

\subsection{Span-to-Token Projection and Content Filtering}
\label{app:token_projection}

To project each character span $w \in \mathcal{W}_{i,t,c}$ onto candidate token indices $\mathcal{I}_\theta(w) \subseteq \{1, \dots, L_{it}\}$, text spans in \texttt{reasoning} and \texttt{output} are aligned via direct character-offset translation, while spans inside \texttt{tool\_call} parts are matched structurally by call index and JSON field path across each family's native tool-call syntax.
Tokenizer offset mapping then collects all target tokens intersecting the projected character interval.
Tokens consisting purely of template scaffolding (e.g., special tags, JSON delimiters, and call IDs) are excluded from $\mathcal{I}_\theta(w)$, whereas semantic content tokens---including tool names, argument keys/values, and mixed boundary tokens---are retained for scoring.

\section{Implementation, SFT, and Serving Details}
\label{app:impl}

\subsection{Aggregation Weighting Schemes}
\label{app:weightings}

Let $\mathcal{U}_c = \{(i, t, w) : c \in \mathcal{C}_i,\; t \in \mathcal{S}_{i,c},\; w \in \mathcal{W}_{i,t,c}\}$ denote the scored spans for capability $c$, $\mathcal{U} = \{(c, i, t, w) : c \in \mathcal{C},\; (i, t, w) \in \mathcal{U}_c\}$ the union across capabilities, and $\mathcal{U}_i = \{(c, t, w) : (c, i, t, w) \in \mathcal{U}\}$ the scored spans belonging to task $i$.
In addition to the default \emph{span-equal} aggregate $s_{\mathrm{agg}}(\theta) = \frac{1}{|\mathcal{U}|} \sum_{(c,i,t,w) \in \mathcal{U}} \bar{\phi}_\theta(i, t, w)$ (\S\ref{sec:scoring_aggregation}), we evaluate two alternative weightings in \S\ref{sec:scoring_ablation}:
\begin{align}
  s_{\mathrm{agg}}^{\mathrm{task}}(\theta) &= \frac{1}{|\mathcal{D}|} \sum_{i \in \mathcal{D}} \left( \frac{1}{|\mathcal{U}_i|} \sum_{(c,t,w) \in \mathcal{U}_i} \bar{\phi}_\theta(i, t, w) \right) \label{eq:task_equal} \\
  s_{\mathrm{agg}}^{\mathrm{cap}}(\theta) &= \frac{1}{|\mathcal{C}_{\mathrm{obs}}|} \sum_{c \in \mathcal{C}_{\mathrm{obs}}} s_c(\theta), \label{eq:cap_equal}
\end{align}
where $\mathcal{D} = \{i : \mathcal{U}_i \neq \emptyset\}$ is the set of scored tasks and $\mathcal{C}_{\mathrm{obs}} = \{c \in \mathcal{C} : \mathcal{U}_c \neq \emptyset\}$ is the set of observed capabilities ($|\mathcal{C}_{\mathrm{obs}}| = 10$).
Eq.~\eqref{eq:task_equal} assigns equal weight to every task regardless of its span count, while Eq.~\eqref{eq:cap_equal} assigns equal weight to every capability regardless of corpus frequency.
For NLL comparisons, span-averaged mean NLL is negated before computing Spearman $\rho$ so that higher scores indicate stronger models across all metrics.

\subsection{Model Inventory and vLLM Serving Protocol}
\label{app:serving}

Table~\ref{tab:model_inventory} lists the seven instruction-tuned models and three OLMo-3-7B Stage~3 pre-training checkpoints evaluated in this work together with their parameter counts and context limits.
Both static CATS scoring and live OmniaBench rollouts run on vLLM~\cite{kwon2023efficient} in \texttt{bfloat16} precision using each model's native \texttt{max\_model\_len} and tool-call parser.
Across all $644$ OmniaBench tasks, DeepSeek-V4.1-Flash serves as both the interactive user simulator and rubric judge, and downstream performance is reported as mean task-level rubric score overall and per capability subset.

\begin{table}[!ht]
  \centering
  \small
  \setlength{\tabcolsep}{6pt}
  \begin{tabular}{@{}lrr@{}}
    \toprule
    \textbf{Model} & \textbf{Params} & \textbf{Max Len} \\
    \midrule
    Qwen3.5-9B              & 9B & 262{,}144 \\
    Qwen3.5-4B              & 4B & 262{,}144 \\
    Ministral-3-8B-Instruct & 8B & 262{,}144 \\
    Qwen3-8B                & 8B & 40{,}960 \\
    Qwen3-4B                & 4B & 40{,}960 \\
    Hunyuan-4B-Instruct     & 4B & 262{,}144 \\
    OLMo-3-7B-Instruct      & 7B & 65{,}536 \\
    \midrule
    OLMo-3-7B Step~1k       & 7B & 65{,}536 \\
    OLMo-3-7B Step~6k       & 7B & 65{,}536 \\
    OLMo-3-7B Step~11k      & 7B & 65{,}536 \\
    \bottomrule
  \end{tabular}
  \caption{Evaluated instruction-tuned models (top) and OLMo-3-7B Stage~3 base checkpoints (bottom), with parameter counts and native \texttt{max\_model\_len} limits.}
  \label{tab:model_inventory}
\end{table}

\subsection{Base-Checkpoint SFT Protocol}
\label{app:sft_protocol}

To obtain downstream OmniaBench rollout targets for the three OLMo-3-7B Stage~3 checkpoints (\S\ref{sec:pre_sft_readiness}), we fine-tune each checkpoint independently using an identical full-parameter SFT recipe on a shared $10\text{k}$-example stratified subset drawn from the public \texttt{swiss-ai/Apertus-v1.5-SFT-mix} training corpus (Table~\ref{tab:sft_hyperparams}).
The subset spans nine domains ($6{,}000$ tool-calling, $1{,}500$ instruction-following, $800$ code, $500$ multilingual, $500$ math, $300$ chat QA, $200$ medical, $100$ science, and $100$ safety examples) so that all three checkpoints see identical training examples in the same order.
All three runs use the same frozen OLMo-3-7B-Instruct template (\S\ref{app:frozen_template}) with assistant-only cross-entropy loss, and each resulting checkpoint is evaluated via live rollouts across all $644$ OmniaBench tasks.

\begin{table}[!ht]
  \centering
  \small
  \setlength{\tabcolsep}{5pt}
  \begin{tabular}{@{}ll@{}}
    \toprule
    \textbf{Hyperparameter} & \textbf{Value} \\
    \midrule
    Training regime           & Full-parameter SFT \\
    Dataset source            & Apertus-v1.5-SFT-mix \\
    Dataset size              & 10k stratified (seed~42) \\
    Max sequence length       & 65{,}536 \\
    Loss masking              & Assistant tokens only \\
    Epochs / global batch     & 1 epoch / 32 \\
    Optimizer / learning rate & AdamW / $5.0 \times 10^{-6}$ \\
    LR schedule / warmup      & Linear decay / $0.03$ \\
    Weight decay / grad norm  & $0.0$ / $1.0$ \\
    Precision                 & BF16 \\
    \bottomrule
  \end{tabular}
  \caption{Shared SFT hyperparameters applied identically to OLMo-3-7B Stage~3 checkpoints (Steps~1k, 6k, and 11k) prior to live OmniaBench evaluation.}
  \label{tab:sft_hyperparams}
\end{table}

\begin{table*}[!ht]
  \centering
  \small
  \setlength{\tabcolsep}{6pt}
  \begin{tabular}{@{}lrrrrr@{}}
    \toprule
    \textbf{Model} & \textbf{Rollout} & \textbf{CATS $b{=}1$} & \textbf{CATS $b{=}8$} & \textbf{Speedup ($b{=}1$)} & \textbf{Speedup ($b{=}8$)} \\
    \midrule
    Hunyuan-4B-Instruct     & 170.41 & 7.86  & 5.62 & 21.7$\times$ & 30.3$\times$ \\
    Qwen3.5-9B              & 143.50 & 9.45  & 5.87 & 15.2$\times$ & 24.5$\times$ \\
    Qwen3.5-4B              & 129.97 & 8.21  & 5.62 & 15.8$\times$ & 23.1$\times$ \\
    OLMo-3-7B-Instruct      & 125.27 & 8.53  & 5.77 & 14.7$\times$ & 21.7$\times$ \\
    Qwen3-8B                & 84.42  & 8.93  & 5.78 & 9.5$\times$  & 14.6$\times$ \\
    Ministral-3-8B-Instruct & 84.42  & 10.00 & 6.38 & 8.4$\times$  & 13.2$\times$ \\
    Qwen3-4B                & 59.45  & 7.89  & 5.42 & 7.5$\times$  & 11.0$\times$ \\
    \midrule
    Mean across 7 models    & 113.92 & 8.70  & 5.78 & 13.3$\times$ & 19.8$\times$ \\
    \bottomrule
  \end{tabular}
  \caption{Per-model computational cost in GPU-seconds per sample under matched serving configurations, comparing live rollouts against CATS ($k = 1$) at batch sizes $b = 1$ and $b = 8$, along with the corresponding speedups.}
  \label{tab:efficiency_breakdown}
\end{table*}

\begin{table*}[!ht]
  \centering
  \scriptsize
  \setlength{\tabcolsep}{3.6pt}
  \begin{tabular}{@{}lrrrrrrr@{}}
    \toprule
    & \textbf{Qwen3.5-9B} & \textbf{Qwen3.5-4B} & \textbf{Ministral-8B} & \textbf{Qwen3-8B} & \textbf{Qwen3-4B} & \textbf{Hunyuan-4B} & \textbf{OLMo3-7B} \\
    \midrule
    \multicolumn{8}{@{}l}{\emph{CATS Top-5 hit rate (\%) at $k = 1$}} \\
    \quad Aggregate $s_{\mathrm{agg}}(\theta)$ & 93.2 & 92.5 & 88.5 & 87.8 & 86.8 & 84.9 & 83.7 \\
    \quad Information Gathering        & 90.0 & 89.2 & 81.6 & 80.3 & 78.5 & 76.5 & 75.3 \\
    \quad Task Understanding           & 92.6 & 91.7 & 86.8 & 86.7 & 85.6 & 83.3 & 81.2 \\
    \quad Data Analysis                & 88.7 & 87.5 & 84.3 & 82.0 & 80.4 & 77.5 & 78.9 \\
    \quad Interactive Collab.          & 89.9 & 88.5 & 87.5 & 84.0 & 83.0 & 78.7 & 82.6 \\
    \quad Planning \& Decision         & 92.4 & 91.5 & 86.7 & 86.4 & 85.4 & 83.4 & 81.3 \\
    \quad Reliability \& Safety        & 91.5 & 90.6 & 87.3 & 86.7 & 85.8 & 84.7 & 83.6 \\
    \quad State Management             & 95.7 & 95.4 & 92.9 & 92.0 & 91.4 & 90.0 & 88.8 \\
    \quad Tool Use                     & 97.4 & 97.1 & 95.1 & 94.9 & 94.7 & 93.5 & 92.6 \\
    \quad Code \& Programmatic         & 98.1 & 98.2 & 97.1 & 96.7 & 95.9 & 93.6 & 95.2 \\
    \quad Office \& Doc.\ Handling     & 99.6 & 99.7 & 99.6 & 99.4 & 99.4 & 99.1 & 98.4 \\
    \midrule
    \multicolumn{8}{@{}l}{\emph{Downstream OmniaBench mean rubric score (\%)}} \\
    \quad Whole suite (644 tasks)      & 72.3 & 66.8 & 39.0 & 36.0 & 28.0 & 14.4 & 8.0 \\
    \quad Information Gathering        & 72.3 & 66.8 & 39.0 & 36.0 & 28.0 & 14.4 & 8.0 \\
    \quad Task Understanding           & 72.3 & 66.8 & 39.0 & 36.0 & 28.0 & 14.4 & 8.0 \\
    \quad Data Analysis                & 71.5 & 65.0 & 39.5 & 36.9 & 29.1 & 15.5 & 8.9 \\
    \quad Interactive Collab.          & 74.6 & 65.1 & 45.3 & 51.3 & 41.4 & 23.2 & 12.3 \\
    \quad Planning \& Decision         & 72.3 & 66.9 & 38.5 & 35.6 & 27.6 & 14.1 & 7.8 \\
    \quad Reliability \& Safety        & 75.1 & 68.3 & 39.9 & 38.9 & 30.0 & 15.7 & 8.4 \\
    \quad State Management             & 74.8 & 68.5 & 38.8 & 37.3 & 28.7 & 14.5 & 7.4 \\
    \quad Tool Use                     & 72.3 & 66.8 & 39.0 & 36.0 & 28.0 & 14.4 & 8.0 \\
    \quad Code \& Programmatic         & 75.3 & 70.4 & 32.4 & 26.2 & 23.0 & 9.6  & 8.4 \\
    \quad Office \& Doc.\ Handling     & 74.5 & 64.9 & 36.8 & 38.4 & 26.6 & 15.0 & 8.2 \\
    \bottomrule
  \end{tabular}
  \caption{Full capability matrices behind Figure~\ref{fig:alignment_results}. Top block: CATS Top-5 hit rate (\%) on capability spans ($k = 1$). Bottom block: downstream mean task-level rubric score (\%) on each capability's labelled task subset. Columns are ordered by whole-suite downstream rollout score. Because \emph{Information Gathering}, \emph{Task Understanding}, and \emph{Tool Use} are required across all $644$ tasks, their task-level rollout subsets coincide with the whole suite, whereas CATS scores distinct sub-turn spans for each.}
  \label{tab:capability_matrices}
\end{table*}

\subsection{Efficiency Benchmarking and Amortization Accounting}
\label{app:efficiency_protocol}

To measure computational cost under strictly matched hardware and serving configurations (\S\ref{sec:efficiency}), we benchmark all seven instruction-tuned models on identical devices in vLLM (\texttt{bfloat16}) using each model's own \texttt{max\_model\_len} (Table~\ref{tab:model_inventory}).
Per-sample cost excludes one-time model loading and offline rubric judging.
Table~\ref{tab:efficiency_breakdown} reports the per-model measurements underlying Figure~\ref{fig:efficiency}(a).
For the cumulative OmniaBench curves in Figure~\ref{fig:efficiency}(b), per-candidate GPU-hours multiply each model's measured per-sample cost by the respective evaluation corpus size ($644$ tasks for live rollouts; $402$ trajectories for static CATS).

\section{Full Quantitative Results and Ablation Breakdowns}
\label{app:matrices}

\subsection{Full Capability Matrices on Instruction-Tuned Models}
\label{app:instruct_matrices}

Table~\ref{tab:capability_matrices} provides the full $7 \times 10$ CATS Top-5 hit rate and downstream OmniaBench rubric score matrices behind Figure~\ref{fig:alignment_results}, ordered by whole-suite downstream rollout score.
Table~\ref{tab:capability_alignment} summarizes the corresponding per-capability Spearman $\rho$, extreme CATS values, and cross-model spreads (pp). Six of ten capabilities reach $\rho = 1.000$ and the remaining four reach $0.929$--$0.964$ (macro $\rho = 0.975$).

\begin{table}[!ht]
  \centering
  \small
  \setlength{\tabcolsep}{4.0pt}
  \begin{tabular}{@{}lrrrr@{}}
    \toprule
    \textbf{Capability} & $\boldsymbol{\rho}$ & \textbf{min} & \textbf{max} & \textbf{spread (pp)} \\
    \midrule
    Information Gathering          & 1.000 & 75.3 & 90.0 & 14.7 \\
    Task Understanding             & 1.000 & 81.2 & 92.6 & 11.4 \\
    Data Analysis                  & 0.964          & 77.5 & 88.7 & 11.2 \\
    Interactive Collab.            & 0.929          & 78.7 & 89.9 & 11.1 \\
    Planning \& Decision           & 1.000 & 81.3 & 92.4 & 11.0 \\
    Reliability \& Safety          & 1.000 & 83.6 & 91.5 & 8.0 \\
    State Management               & 1.000 & 88.8 & 95.7 & 6.9 \\
    Tool Use                       & 1.000 & 92.6 & 97.4 & 4.8 \\
    Code \& Programmatic           & 0.929          & 93.6 & 98.2 & 4.6 \\
    Office \& Doc.\ Handling       & 0.929          & 98.4 & 99.7 & 1.3 \\
    \midrule
    Macro mean                     & 0.975          & ---  & ---  & --- \\
    \bottomrule
  \end{tabular}
  \caption{Per-capability Spearman rank correlation ($\rho$) between CATS ($k = 1$, Top-5) and downstream capability-subset rollout scores across the seven instruction-tuned models, ordered by CATS spread (pp; computed from unrounded values).}
  \label{tab:capability_alignment}
\end{table}

\subsection{Sparse Selection Strategies and Budget Sweep}
\label{app:sparse_detail}

Table~\ref{tab:selection_strategies} compares span-anchored First-$1$ against matched-budget \emph{Prefix-$4$} ($11.4\%$ of turns) and uniform \emph{Random} ($10.8\%$ of turns) baselines over the $402$-trajectory corpus ($14{,}138$ turns).
Unlike Prefix-$4$ (which drops late-emerging capabilities) and Random sampling (which drops macro coverage to $72.3\%$ empirically and $72.5\%$ in expectation while inflating cumulative prefill by $1.7\times$), First-$1$ preserves $100.0\%$ coverage of evidenced capability pairs at minimal prefill cost.
Table~\ref{tab:budget_sweep} details the First-$k$ budget sweep ($k \in \{1, 2, 4, 8, \infty\}$) behind Figure~\ref{fig:budget_ablation}, showing that $k = 1$ achieves near-ceiling ranking fidelity while cutting cumulative prefill by $93.8\%$.

\begin{table}[!ht]
  \centering
  \small
  \setlength{\tabcolsep}{5pt}
  \begin{tabular}{@{}lrrr@{}}
    \toprule
    \textbf{Capability} & \textbf{First-$1$} & \textbf{Prefix-$4$} & \textbf{Random} \\
    \midrule
    Task Understanding          & \textbf{100.0} & 98.5  & 87.7 \\
    Information Gathering       & \textbf{100.0} & 99.5  & 92.2 \\
    Planning \& Decision        & \textbf{100.0} & 100.0 & 93.2 \\
    State Management            & \textbf{100.0} & 93.6  & 92.5 \\
    Tool Use                    & \textbf{100.0} & 99.8  & 92.7 \\
    Code \& Programmatic        & \textbf{100.0} & 12.5  & 46.9 \\
    Data Analysis               & \textbf{100.0} & 23.4  & 53.4 \\
    Office \& Doc.\ Handling    & \textbf{100.0} & 44.9  & 41.9 \\
    Interactive Collab.         & \textbf{100.0} & 37.0  & 47.7 \\
    Reliability \& Safety       & \textbf{100.0} & 70.6  & 76.7 \\
    \midrule
    Macro coverage (\%)         & \textbf{100.0} & 68.0  & 72.5$^\dagger$ \\
    Retained turns (\%)         & 10.8           & 11.4  & 10.8 \\
    Mean cum.\ prefill (k tok.) & \textbf{41.6}  & ---   & 71.9 \\
    \bottomrule
  \end{tabular}
  \caption{Per-capability coverage (\%) of evidenced $(\text{trajectory}, \text{capability})$ pairs under matched-budget turn selection strategies over the $402$-trajectory corpus ($14{,}138$ turns). Random reports analytical expected coverage under $10.8\%$ uniform sampling without replacement ($^\dagger$fixed-seed draw achieves $72.3\%$ macro coverage and $71.9\text{k}$ mean cumulative prefill tokens, $1.7\times$ First-$1$).}
  \label{tab:selection_strategies}
\end{table}

\begin{table}[!ht]
  \centering
  \scriptsize
  \setlength{\tabcolsep}{2.6pt}
  \begin{tabular}{@{}lrrrrr@{}}
    \toprule
    \textbf{Metric} & \textbf{$k{=}1$} & \textbf{$k{=}2$} & \textbf{$k{=}4$} & \textbf{$k{=}8$} & \textbf{$k{=}\infty$} \\
    \midrule
    Top-5 macro $\rho$     & \textbf{0.975} & 0.975 & 0.975 & 0.975 & 0.979 \\
    Top-1 macro $\rho$     & 0.946          & 0.946 & 0.954 & 0.954 & 0.954 \\
    Overall Top-5 $\rho$   & 1.000          & 1.000 & 1.000 & 1.000 & 1.000 \\
    \midrule
    Retained turns         & \textbf{1{,}527} & 2{,}550 & 4{,}283 & 6{,}936 & 14{,}138 \\
    Turn share (\%)        & \textbf{10.8}    & 18.0    & 30.3    & 49.1    & 100.0 \\
    Peak prefill (k tok.)  & \textbf{15.8}    & 19.3    & 23.6    & 26.8    & 28.9 \\
    Cum.\ prefill (k tok.) & \textbf{41.6}    & 78.0    & 150.6   & 272.8   & 667.0 \\
    Prefill saving (\%)    & \textbf{93.8}    & 88.3    & 77.4    & 59.1    & 0.0 \\
    \bottomrule
  \end{tabular}
  \caption{First-$k$ budget sweep over the $402$-trajectory corpus ($14{,}138$ turns), detailing Figure~\ref{fig:budget_ablation}. $k{=}1$ is the CATS default and $k{=}\infty$ denotes full all-turn scoring; prefill token lengths are measured using the Qwen3.5-9B tokenizer.}
  \label{tab:budget_sweep}
\end{table}

\subsection{Scoring Metrics and Aggregation Weightings}
\label{app:scoring_detail}

Table~\ref{tab:metric_breakdown} compares negative NLL, Top-1 hit rate, and Top-5 hit rate (CATS) at $k = 1$ across all ten capabilities and across the alternative aggregate weighting schemes (task-equal and capability-equal; \S\ref{app:weightings}).
Negative NLL degrades markedly across heterogeneous model families (macro $\rho = 0.796$), falling to $0.500$ on open-ended \emph{Interactive Collaboration} and $0.714$ under task-equal aggregation.
Strict Top-1 improves macro $\rho$ to $0.946$ but still struggles on \emph{Interactive Collaboration} ($0.643$) and drops to $0.964$ under capability-equal aggregation.
Top-5 achieves the highest macro correlation ($0.975$), lifts \emph{Interactive Collaboration} to $0.929$, and is the only metric that preserves exact aggregate rollout ranking ($\rho = 1.000$) across both alternative aggregation weightings.

\begin{table}[!ht]
  \centering
  \small
  \setlength{\tabcolsep}{4.5pt}
  \begin{tabular}{@{}lrrr@{}}
    \toprule
    \textbf{Capability / Aggregate} & \textbf{$-$NLL} & \textbf{Top-1} & \textbf{Top-5} \\
    \midrule
    Task Understanding             & 0.964 & 1.000 & 1.000 \\
    Information Gathering          & 0.679 & 1.000 & 1.000 \\
    Planning \& Decision           & 0.893 & 1.000 & 1.000 \\
    State Management               & 0.821 & 1.000 & 1.000 \\
    Tool Use                       & 0.857 & 1.000 & 1.000 \\
    Code \& Programmatic           & 0.679 & \textbf{0.964} & 0.929 \\
    Data Analysis                  & 0.893 & \textbf{0.964} & \textbf{0.964} \\
    Office \& Doc.\ Handling       & 0.786 & 0.893          & \textbf{0.929} \\
    Interactive Collaboration      & 0.500 & 0.643          & \textbf{0.929} \\
    Reliability \& Safety          & 0.893 & 1.000 & 1.000 \\
    \midrule
    10-cap.\ macro mean            & 0.796 & 0.946          & \textbf{0.975} \\
    Overall (task-equal)           & 0.714 & 1.000 & 1.000 \\
    Overall (capability-equal)     & 0.821 & 0.964          & 1.000 \\
    \bottomrule
  \end{tabular}
  \caption{Spearman $\rho$ breakdown across scoring metrics and alternative aggregation weightings across the seven instruction-tuned models at $k = 1$ (behind Figure~\ref{fig:scoring_protocol}(a)).}
  \label{tab:metric_breakdown}
\end{table}

\subsection{Span Localization (CATS vs.\ FTS) and Base Checkpoint Progression}
\label{app:fts_base_detail}

\begin{table*}[!ht]
  \centering
  \scriptsize
  \setlength{\tabcolsep}{4.5pt}
  \begin{tabular}{@{}lrrrrrr@{}}
    \toprule
    \textbf{Capability} & \textbf{Span Share (\% all)} & \textbf{Span Share (\% content)} & \textbf{CATS Mean (\%)} & \textbf{FTS Mean (\%)} & \textbf{CATS Spread (pp)} & \textbf{FTS Spread (pp)} \\
    \midrule
    Information Gathering       & 10.0 & 12.2 & 81.60 & 88.95 & 14.72 & 10.01 \\
    Data Analysis               & 2.3  & 2.4  & 82.79 & 88.81 & 11.16 & 9.98 \\
    Interactive Collaboration   & 1.7  & 1.7  & 84.88 & 88.35 & 11.15 & 9.85 \\
    Planning \& Decision        & 16.0 & 17.6 & 86.71 & 88.94 & 11.04 & 10.01 \\
    Task Understanding          & 14.5 & 15.9 & 86.86 & 88.95 & 11.38 & 10.01 \\
    Reliability \& Safety       & 3.0  & 3.3  & 87.09 & 88.92 & 7.99  & 9.95 \\
    State Management            & 46.6 & 55.7 & 92.33 & 88.99 & 6.86  & 10.02 \\
    Tool Use                    & 83.5 & 93.8 & 95.03 & 88.95 & 4.80  & 10.01 \\
    Code \& Programmatic        & 6.3  & 6.8  & 96.40 & 89.15 & 4.55  & 10.01 \\
    Office \& Doc.\ Handling    & 8.2  & 9.6  & 99.33 & 89.02 & 1.31  & 9.90 \\
    \midrule
    Across-cap.\ std (pp)       & ---  & ---  & \textbf{5.81} & 0.21 & \multicolumn{2}{c}{($28\times$ collapse under FTS)} \\
    \bottomrule
  \end{tabular}
  \caption{CATS vs.\ unlocalized Full-Trajectory Scoring (FTS) across ten capabilities on the seven instruction-tuned models at $k = 1$ (ordered by CATS mean, matching Figure~\ref{fig:scoring_protocol}(b), left). \emph{Span Share} reports the percentage of assistant-turn tokens covered by each capability's spans under the Qwen3.5-9B tokenizer.}
  \label{tab:fts_instruct}
\end{table*}

\begin{table*}[!ht]
  \centering
  \scriptsize
  \setlength{\tabcolsep}{3.4pt}
  \begin{tabular}{@{}lrrrrrrrrrrrr@{}}
    \toprule
    & \multicolumn{4}{c}{\textbf{Pre-SFT CATS Top-5 (\%)}} & \multicolumn{4}{c}{\textbf{Pre-SFT FTS Top-5 (\%)}} & \multicolumn{4}{c}{\textbf{Post-SFT Rollout Rubric (\%)}} \\
    \cmidrule(lr){2-5} \cmidrule(lr){6-9} \cmidrule(lr){10-13}
    \textbf{Capability} & \textbf{1k} & \textbf{6k} & \textbf{11k} & $\boldsymbol{\Delta}$ \textbf{(pp)} & \textbf{1k} & \textbf{6k} & \textbf{11k} & $\boldsymbol{\Delta}$ \textbf{(pp)} & \textbf{1k} & \textbf{6k} & \textbf{11k} & $\boldsymbol{\Delta}$ \textbf{(pp)} \\
    \midrule
    Aggregate / Whole Suite     & 84.92 & 85.57 & 86.29 & $+1.37$ & 84.33 & 85.10 & 85.72 & $+1.39$ & 1.79 & 1.99 & 3.44 & $+1.65$ \\
    \midrule
    Task Understanding          & 83.42 & 84.29 & 85.07 & $+1.65$ & 84.33 & 85.10 & 85.72 & $+1.39$ & 1.79 & 1.99 & 3.44 & $+1.65$ \\
    Information Gathering       & 76.59 & 77.50 & 78.24 & $+1.66$ & 84.33 & 85.10 & 85.72 & $+1.39$ & 1.79 & 1.99 & 3.44 & $+1.65$ \\
    Planning \& Decision        & 83.39 & 84.24 & 85.02 & $+1.63$ & 84.33 & 85.09 & 85.71 & $+1.39$ & 1.63 & 1.91 & 3.13 & $+1.51$ \\
    State Management            & 89.55 & 89.86 & 90.38 & $+0.83$ & 84.37 & 85.13 & 85.76 & $+1.39$ & 1.69 & 1.80 & 3.00 & $+1.31$ \\
    Tool Use                    & 91.91 & 91.89 & 92.89 & $+0.98$ & 84.33 & 85.10 & 85.72 & $+1.39$ & 1.79 & 1.99 & 3.44 & $+1.65$ \\
    Code \& Programmatic        & 92.86 & 96.01 & 94.92 & $+2.05$ & 84.36 & 85.70 & 86.06 & $+1.70$ & 0.00 & 1.57 & 4.10 & $+4.10$ \\
    Data Analysis               & 79.24 & 80.23 & 81.24 & $+2.00$ & 84.25 & 85.01 & 85.65 & $+1.40$ & 1.92 & 1.80 & 3.42 & $+1.50$ \\
    Office \& Doc.\ Handling    & 97.91 & 98.16 & 98.27 & $+0.35$ & 84.40 & 85.07 & 85.75 & $+1.35$ & 1.98 & 1.11 & 2.21 & $+0.23$ \\
    Interactive Collaboration   & 83.14 & 83.93 & 85.05 & $+1.91$ & 83.89 & 84.63 & 85.32 & $+1.43$ & 2.07 & 2.74 & 4.49 & $+2.42$ \\
    Reliability \& Safety       & 84.62 & 85.30 & 85.74 & $+1.11$ & 84.32 & 85.07 & 85.73 & $+1.41$ & 2.01 & 2.01 & 3.52 & $+1.52$ \\
    \midrule
    Across-cap.\ $\Delta$ std (pp) & \multicolumn{4}{r}{\textbf{0.54}} & \multicolumn{4}{r}{0.09 ($6\times$ collapse)} & \multicolumn{4}{r}{0.93} \\
    \bottomrule
  \end{tabular}
  \caption{Complete OLMo-3-7B Stage~3 pre-training progression (Steps~1k, 6k, and 11k; $\Delta$ denotes Step~1k-to-11k gain in percentage points, computed from unrounded scores before display) across all ten capabilities. Pre-SFT CATS and FTS are evaluated on all $402$ verified trajectories ($k = 1$) under the frozen OLMo-3-7B-Instruct template; post-SFT rollout scores are evaluated on all $644$ OmniaBench tasks after shared 10k-example SFT.}
  \label{tab:base_full}
\end{table*}

Table~\ref{tab:fts_instruct} quantifies token sparsity and diagnostic signal collapse on the seven instruction-tuned models (underlying Figure~\ref{fig:scoring_protocol}(b), left).
Measured on the Qwen3.5-9B tokenizer over the $k = 1$ selected turns, capability-critical spans comprise only $1.7\%$ of turn tokens for \emph{Interactive Collaboration}, $2.3\%$ for \emph{Data Analysis}, and $3.0\%$ for \emph{Reliability \& Safety}.
When averaging Top-5 hit rates uniformly over all turn tokens grouped only by task-level labels (FTS), every capability collapses toward a nearly flat baseline ($88.4\%$--$89.1\%$), compressing the seven-model mean across-capability standard deviation by $28\times$ ($5.81$ to $0.21\text{ pp}$) and flattening cross-model spreads from $1.3$--$14.7\text{ pp}$ into $9.9$--$10.0\text{ pp}$.

Finally, Table~\ref{tab:base_full} presents the complete progression of OLMo-3-7B Stage~3 base checkpoints (Steps~1k, 6k, and 11k) across all ten capabilities for pre-SFT CATS Top-5, pre-SFT unlocalized FTS Top-5, and post-SFT OmniaBench rollout rubric scores (underlying Figures~\ref{fig:base_checkpoints} and \ref{fig:scoring_protocol}(b), right).
Whereas CATS reveals heterogeneous capability emergence spanning $+0.35\text{ pp}$ (\emph{Office \& Document Handling}) to $+2.05\text{ pp}$ (\emph{Code \& Programmatic Operations}; across-capability gain standard deviation $0.54\text{ pp}$) that aligns with post-SFT downstream gains, FTS washes out these capability differences into a narrow $+1.35$--$+1.70\text{ pp}$ band (standard deviation $0.09\text{ pp}$, a $6\times$ collapse).

\end{document}